\documentclass[letterpaper]{article} 
\usepackage{aaai2027}  
\usepackage[hyphens]{url}  
\usepackage{graphicx} 
\usepackage{natbib}  
\usepackage{caption} 
\usepackage{algorithm}
\usepackage{algpseudocode}

\usepackage{amsfonts}
\usepackage{mathtools}
\usepackage{mathrsfs}

\usepackage{tabularx}
\usepackage{array}
\usepackage{ragged2e}
\usepackage{multirow}
\usepackage{makecell}

\usepackage{xcolor}
\usepackage{comment}
\usepackage{nicefrac}
\usepackage{pifont}

\newcommand{\ours}{\textsc{ANCHORS}}

\newcommand{\cmark}{\ding{51}}
\newcommand{\xmark}{\ding{55}}

\usepackage{newfloat}
\usepackage{listings}
\DeclareCaptionStyle{ruled}{labelfont=normalfont,labelsep=colon,strut=off} 
\floatstyle{ruled}
\newfloat{listing}{tb}{lst}{}
\floatname{listing}{Listing}

\usepackage{amssymb}
\usepackage{amsmath}
\usepackage[capitalize]{cleveref}
\crefname{figure}{Figure}{Figures}
\crefname{table}{Table}{Tables}
\crefname{subtable}{Table}{Tables}
\Crefname{subtable}{Table}{Tables}
\crefname{section}{Section}{Sections}
\crefname{subsection}{Section}{Sections}
\crefname{subsubsection}{Section}{Sections}
\crefname{equation}{Equation}{Equations}
\crefname{algorithm}{Algorithm}{Algorithms}
\crefname{appendix}{Appendix}{Appendices}
\crefname{theorem}{Theorem}{Theorems}
\crefname{lemma}{Lemma}{Lemmas}
\crefname{proposition}{Proposition}{Propositions}
\crefname{corollary}{Corollary}{Corollaries}
\crefname{definition}{Definition}{Definitions}
\crefname{remark}{Remark}{Remarks}

\usepackage{booktabs}

\title{Unpaired Image-to-Image Translation via Anchored Feature Alignment and Structural Preservation}

\author{
    Geonhee Han\textsuperscript{\rm 1},
    Youngseo Kim\textsuperscript{\rm 1},
    Dohyun Kim\textsuperscript{\rm 1},\\
    Sehwan Park\textsuperscript{\rm 1},
    Seung Wook Kim\textsuperscript{\rm 2},
    Paul Hongsuck Seo\textsuperscript{\rm 1}
}

\affiliations{
    \textsuperscript{\rm 1}Dept. of CSE, Korea University\\
    \textsuperscript{\rm 2}KAIST AI\\
    \{rtrt505, xwsa568, a12s12, shp216, phseo\}@korea.ac.kr,
    seungwookk@kaist.ac.kr
}

\begin{document}

\maketitle

\begin{abstract}
We propose \ours{}, a novel framework that reintroduces explicit matching supervision into unpaired image-to-image translation. To overcome the limitations of indirect constraints like cycle-consistency, \ours{} establishes explicit feature-space correspondences through two synergistic objectives: Anchored Feature Alignment, which dynamically identifies analogous semantic regions for target adaptation, and Structural Preservation, which utilizes higher-order relational affinities to maintain source topology. To ensure backbone-agnostic generalizability, we introduce a latent coupling mechanism that anchors these objectives to generative trajectories, enabling the use of pretrained priors without any architectural modifications. Extensive experiments on natural and medical imaging benchmarks demonstrate that \ours{} achieves state-of-the-art performance in producing semantically and structurally consistent translations.
\end{abstract}

\section{Introduction}
Image-to-image translation maps an image from a source domain to a target domain while preserving the semantic content and spatial structure of the source image. 
In paired settings, aligned source–target examples provide direct pixel- or feature-level supervision for learning cross-domain correspondences~\cite{pix2pix, PhotographicIS_paired}. 
Acquiring such pairs, however, is costly or even infeasible for many real-world applications.
Unpaired image-to-image translation instead learns from independently collected source and target images, making it applicable when aligned data are unavailable~\cite{cyclegan, unpair-review}. 
The fundamental difficulty in this unpaired setting is the complete absence of aligned ground-truth targets for individual source images. 
Without a paired structural reference, it is inherently ambiguous which specific regions in the translated output should match which patterns in the target domain, making explicit matching supervision challenging.

Many classical unpaired translation methods combine adversarial learning with cycle consistency~\cite{cyclegan, unpair-review}. 
Adversarial learning encourages translated images to follow the target-domain distribution, while cycle consistency promotes reconstruction of the source image after reverse translation. 
These objectives do not directly specify which aspects of the source structure should be retained during translation. 
Distribution matching alone does not establish instance-level correspondence, and successful cycle reconstruction does not necessarily imply semantic fidelity~\cite{chu2017cyclegan_steganography}.
While recent efforts leverage pretrained generative priors for higher-quality translation, they face a fundamental structural mismatch. 
Standard generative models are inherently designed to map noise to images, whereas translation requires mapping a source image to a target. 
To force source images into these architectures, existing methods inject strong inductive biases through backbone-specific modifications~\cite{cyclegan-turbo,cyclevar}. 
Consequently, these backbone-specific designs can limit the applicability of existing approaches to diverse pretrained diffusion and flow-matching models that currently dominate the field.

To overcome these limitations, we present \ours{}, a framework that reintroduces explicit matching supervision into unpaired translation.
First, for target visual adaptation, we propose \textit{anchored feature alignment}, which dynamically identifies and links semantically analogous regions between translated outputs and unaligned target images based on semantic feature correspondence.
Second, to rigorously preserve the source structure, we introduce \textit{higher-order affinity matching}.
Matching higher-order intra-image relational profiles reduces sensitivity to domain-specific appearance variations while preserving high-level spatial relationships.
Third, to resolve the fundamental structural mismatch between noise-driven generation and image-driven translation, we introduce a \textit{latent coupling mechanism}.
Instead of relying on rigid, backbone-specific modifications to force images into the network, we invert the source image into a latent state~\cite{ddim, ddib} and initialize the target-conditioned generation from this shared point.
This mechanism couples the source and target generative trajectories through a shared latent state~\cite{scoresde, flowmatching}, allowing our explicit matching objectives to supervise the translation process end-to-end.
By completely decoupling the translation formulation from internal network architectures, our framework seamlessly integrates with diverse, leading diffusion and flow-matching models.
Consequently, \ours{} achieves rigorous source-structure preservation and robust target adaptation entirely without architectural alterations.

Extensive experiments across diverse domains demonstrate the effectiveness and robustness of our approach. 
On both standard natural image benchmarks~\cite{bdd100k} and highly challenging medical cross-modality translation tasks~\cite{synthrad2023}, our method outperforms recent strong baselines. 
By mitigating common issues such as structural degradation and insufficient target adaptation, our framework effectively adopts domain-specific visual characteristics, demonstrating its ability to produce semantically consistent translations.

Our main contributions are summarized as follows:
\begin{itemize}
\item We propose a novel unpaired translation framework driven by explicit feature-space matching, utilizing anchored feature alignment for target adaptation and higher-order affinity matching for structural preservation.
\item We introduce a latent coupling mechanism that integrates these explicit objectives with the generative trajectories of pretrained priors, enabling the use of diverse generative backbones without architectural modifications.
\item We achieve state-of-the-art results on both natural and medical benchmarks, demonstrating that our explicit matching approach effectively overcomes the limitations of implicit supervision and promotes semantically consistent translation.
\end{itemize}

\section{Related Work}
\label{sec:related_work}
\noindent \textbf{Image-to-Image Translation.}\ \ 
Image-to-image translation aims to map images across domains while preserving the underlying content. 
In paired settings, models can leverage direct matching supervision~\citep{pix2pix,pix2pix-hd}, but the difficulty of obtaining aligned data has led the field toward unpaired translation. 
Conventional unpaired methods have predominantly relied on indirect constraints, such as adversarial distribution matching and cycle consistency, to regularize the mapping~\citep{cyclegan,unpair-review}. 
Recent studies have achieved impressive performance by repurposing pretrained generative backbones as functional translators through architectural modifications~\citep{cyclegan-turbo,cyclevar}. 
In contrast, our work reintroduces explicit matching supervision with the inherent generative trajectory of the pretrained model, requiring no architectural modifications. 

\noindent \textbf{Correspondence and Affinity-Based Aggregation.}\ \
Visual correspondence methods establish semantic or geometric relationships
across images.
Prior semantic correspondence studies have explored feature correlations,
geometric consistency, and multi-level visual representations to match related object or scene instances across images~\citep{proposalflow,a2net,dhpf}.
Another line of work refines dense correlation or cost volumes with contextual aggregation, encouraging reliable matches to be supported by neighboring or globally consistent correspondence patterns~\citep{ncnet,cats,catspp,transformermatcher}.
Beyond task-specific models, recent studies show that internal representations from pretrained vision transformers~\citep{splice} and generative models~\citep{unsupsd,dift,diffhf} provide reliable correspondence cues, and their attention features can be distilled to transfer visual characteristics across images~\citep{attention_distillation}.
Building on this correspondence perspective, our method exploits such
correspondence cues to define explicit matching objectives for unpaired
image-to-image translation on top of a pretrained generative prior.
Target-domain anchors enable semantic matching between translated and real
target-domain features, while intra-image affinity matching preserves the
source layout during translation.

\section{Method}
\label{sec:method}
\begin{figure*}[t]
    \centering
    \includegraphics[width=\linewidth]{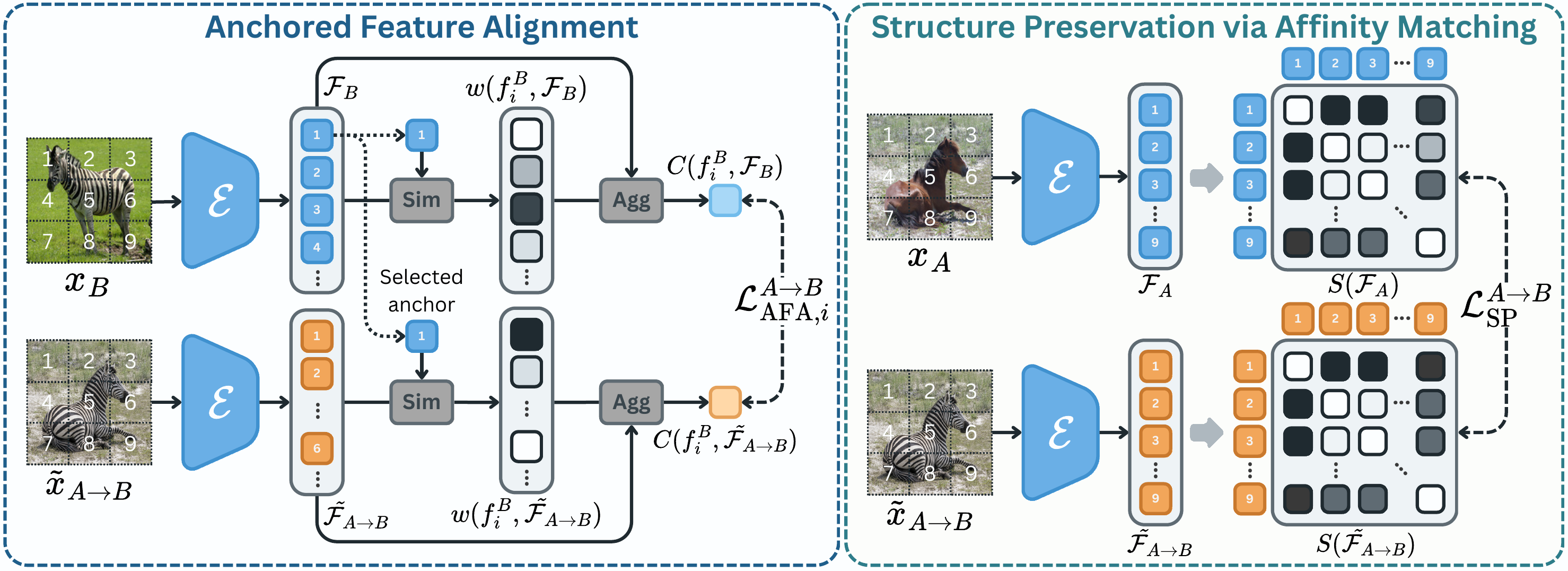}
    \caption{
    Overview of our affinity-based relational objectives.
    (left) Anchored feature alignment uses target-domain anchors to retrieve and aggregate semantically related features from real and translated target-domain feature pools, providing target-adaptation supervision without paired images.
    (right) Structure preservation via affinity matching preserves the source layout by aligning intra-image relational profiles between the source and translated images.
    }
    \label{fig:pipeline}
\end{figure*}

We present \ours{}, a framework that reintroduces explicit matching supervision into unpaired image-to-image translation. Given two unpaired image collections $\mathcal{D}_A$ and $\mathcal{D}_B$ sampled independently from domains $A$ and $B$, our goal is to translate each input image to the target domain while retaining the structural organization of the source image. Formally, we define the trainable translation operator $\mathcal{T}_{\theta}$ and write the two translation directions as:
\begin{equation}
\label{eq:bidirectional_translation}
\tilde{x}_{A\rightarrow B} = \mathcal{T}_{\theta}(x_A),
\qquad
\tilde{x}_{B\rightarrow A} = \mathcal{T}_{\theta}(x_B),
\end{equation}
where $x_A \in \mathcal{D}_A$ and $x_B \in \mathcal{D}_B$. For notational simplicity, we omit the source and target domain conditions from $\mathcal{T}_{\theta}$.
\cref{sec:method:affinity_objectives} introduces our two decoupled explicit matching objectives, illustrated in \cref{fig:pipeline}: anchored feature alignment for target adaptation and higher-order structural consistency for source preservation. 
Subsequently, \cref{sec:method:generative_prior} details how we anchor these objectives to the generative trajectories of a learned prior. 
Finally, \cref{sec:method:objective} outlines the overall training objective.

\subsection{Explicit Matching Objectives for Unpaired Image Translation}
\label{sec:method:affinity_objectives}

\subsubsection{Anchored Feature Alignment.}
\label{sec:method:target_feature_alignment}

We propose a matching paradigm that leverages target-domain anchors to establish a shared semantic reference space, enabling explicit target-domain adaptation without paired ground truths.
Instead of enforcing rigid spatial alignment between unpaired images, we use individual feature embeddings extracted from real target images as semantic probes.
By computing affinities between a given anchor and the dense features of both translated and real target images, we dynamically identify and associate semantically similar regions across the two feature pools without relying on their spatial coordinates.
These affinity scores guide the aggregation of features from both pools, yielding two anchor-conditioned representations: one capturing the semantic context associated with the anchor in real target images and the other capturing the corresponding context in translated images.
By explicitly minimizing the distance between these two aggregated features, we encourage translated images to adopt the target-domain visual characteristics associated with each anchor.
Importantly, this mechanism enables explicit feature matching in an unpaired setting by shifting the alignment objective from rigid spatial correspondence to flexible, semantic-level matching. Because the anchor pools information based on intrinsic visual similarity rather than spatial location, it provides a reliable and direct supervisory signal for target adaptation without requiring paired ground truths.

For simplicity, we first consider the translation from $A$ to $B$.
Specifically, let $\mathcal{F}_B$ and $\tilde{\mathcal{F}}_{A\rightarrow B}$ denote the sets of patch-level feature vectors extracted from the real target images and the translated images, respectively. 
Although we describe the matching mechanism using a single anchor, in practice, we use all real target features $f_i^B \in \mathcal{F}_B$ as anchors simultaneously.
For a given anchor $q \in \mathcal{F}_B$ and a feature pool $\mathcal{K}$, we define the anchor-conditioned representation $C(q, \mathcal{K})$ as a weighted sum of the features in $\mathcal{K}$, with softmax-normalized affinity weights $w(q,k)$:
\begin{equation}
    \label{eq:anchor_conditioned_representation}
    \begin{aligned}
        C(q,\mathcal{K})
        &= \sum_{k \in \mathcal{K}} w(q,k)\,k, \\
        w(q,k)
        &= \frac{\exp\bigl(\operatorname{sim}(q,k)/\tau\bigr)}
                {\sum_{k' \in \mathcal{K}}
                 \exp\bigl(\operatorname{sim}(q,k')/\tau\bigr)},
    \end{aligned}
\end{equation}
where $\tau$ and $\operatorname{sim}(\cdot, \cdot)$ denote a temperature and the cosine similarity function, respectively.

Using this operation, we obtain two anchor-conditioned representations for each anchor $f_i^B \in \mathcal{F}_B$.
Specifically, we compute $C(f_i^B, \mathcal{F}_B)$ and $C(f_i^B, \tilde{\mathcal{F}}_{A\rightarrow B})$ by aggregating real target features and translated features, respectively.
The former captures the semantic context associated with the anchor in real target images, while the latter captures the corresponding context in translated images.
We explicitly align these representations across all anchors by minimizing their mean squared error. We refer to this objective as anchored feature alignment (AFA):
\begin{equation}
    \label{eq:anchored_alignment_ab}
    \mathcal{L}_{\mathrm{AFA}}^{A\rightarrow B}
    =
    \frac{1}{|\mathcal{F}_B|}
    \sum_{f_i^B \in \mathcal{F}_B}
    \left\|
        C(f_i^B, \mathcal{F}_B)
        -
        C(f_i^B, \tilde{\mathcal{F}}_{A\rightarrow B})
    \right\|_2^2 .
\end{equation}
For the reverse mapping $B\rightarrow A$, we symmetrically utilize each $f_i^A \in \mathcal{F}_A$ as an anchor to align the translated features $\tilde{\mathcal{F}}_{B\rightarrow A}$, yielding $\mathcal{L}_{\mathrm{AFA}}^{B\rightarrow A}$.

The overall target alignment objective is the sum of both directions:
\begin{equation}
    \label{eq:anchored_alignment_total}
    \mathcal{L}_{\mathrm{AFA}}
    =
    \mathcal{L}_{\mathrm{AFA}}^{A\rightarrow B}
    +
    \mathcal{L}_{\mathrm{AFA}}^{B\rightarrow A}.
\end{equation}

Crucially, $\mathcal{F}_B$ and $\tilde{\mathcal{F}}_{A\rightarrow B}$ are constructed by merging features across an entire training batch rather than a single pair. This batch-level aggregation provides sufficient semantic diversity to help each anchor retrieve a meaningful correspondence, overcoming the limited semantic coverage inherent to single-image pools.

\subsubsection{Structure Preservation via Affinity Matching.}
\label{sec:method:structural_consistency}

While our anchored feature alignment effectively drives target adaptation, it relies entirely on spatially agnostic semantic matching, leaving the original spatial layout of the source image unconstrained. To explicitly preserve the source structure, we introduce an objective based on feature affinity. Rather than treating local features as isolated appearance descriptors, we reinterpret them through their global context. 
By evaluating how each spatial region relates to all regions within the same image, we construct a dense "relational profile" for every patch.
This self-referential representation abstracts away domain-specific attributes—such as color, texture, and illumination—distilling the image into its intrinsic structural and relational essence.
By enforcing consistency between the relational profiles of the source and translated images, we constrain the translated output to faithfully inherit the spatial structure of the source image.

Unlike anchored feature alignment, which operates at the batch level, structural preservation operates at the individual image level. Specifically, let $\mathcal{F}_A$ and $\tilde{\mathcal{F}}_{A\rightarrow B}$ denote the sets of patch-level feature vectors extracted from the source image $x_A$ and its translated image $\tilde{x}_{A\rightarrow B}$, respectively. 
For any given image $x$ with its feature set $\mathcal{F}_x = \{f_1, \dots, f_N\}$, we define the structural affinity map $S(\mathcal{F}_x) \in \mathbb{R}^{N \times N}$, where the relationship between the $i$-th and $j$-th spatial patches is computed via the previously defined cosine similarity function $\operatorname{sim}(f_i, f_j)$.
Note here that each row $S(\mathcal{F}_x)_i \in \mathbb{R}^N$ serves as the relational profile for the $i$-th patch.
To enforce structural preservation, we minimize the discrepancy $D(\cdot,\cdot)$ between the relational profiles of spatially corresponding patches in the source and translated images: 
\begin{equation}
    \label{eq:sp_loss_ab}
    \mathcal{L}_{\mathrm{SP}}^{A\rightarrow B}
    =
    \frac{1}{N}
    \sum_{i=1}^{N}
    D\left(
        S(\mathcal{F}_A)_i,
        S(\tilde{\mathcal{F}}_{A\rightarrow B})_i
    \right).
\end{equation}
While various discrepancy measures could theoretically serve as $D(\cdot,\cdot)$, we adopt the row-wise KL divergence between softmax-normalized distributions, using the source distribution as the reference. 

For the reverse mapping $B\rightarrow A$, we apply the same formulation using the real image features $\mathcal{F}_B$ and the translated features $\tilde{\mathcal{F}}_{B\rightarrow A}$ to compute $\mathcal{L}_{\mathrm{SP}}^{B\rightarrow A}$. The overall structural preservation objective sums both directions:
\begin{equation}
    \label{eq:sp_loss}
    \mathcal{L}_{\mathrm{SP}}
    =
    \mathcal{L}_{\mathrm{SP}}^{A\rightarrow B}
    +
    \mathcal{L}_{\mathrm{SP}}^{B\rightarrow A}.
\end{equation}

\subsubsection{Higher-order Affinity Matching.}
While the first-order structural affinity map $S(\mathcal{F}_x)$ effectively captures spatial layout, it is ultimately computed directly from raw feature vectors, meaning it may still retain subtle biases from domain-specific appearances.
To further decouple the structural representation from these localized appearance signals, we extend our formulation to higher-order affinities.
Rather than comparing raw features, higher-order affinities evaluate the similarities between the relational profiles themselves. 
Let $S^{(1)}(\mathcal{F}_x) = S(\mathcal{F}_x)$ denote the base affinity map. By treating the relational profiles (the rows) of the $m$-th order map as new feature descriptors, we define the $(m+1)$-th order affinity recursively as:
\begin{equation}
    \label{eq:recursive_relation}
    S^{(m+1)}(\mathcal{F}_x)_{i,j}
    =
    \operatorname{sim}\left(
        S^{(m)}(\mathcal{F}_x)_i,
        S^{(m)}(\mathcal{F}_x)_j
    \right).
\end{equation}
By substituting $S^{(m)}(\mathcal{F}_x)$ 
into our $\mathcal{L}_{\mathrm{SP}}$, the network is trained to align the "relationships of relationships." 
This reduces the direct dependence of the structural constraint on domain-specific local appearance. We adopt second-order affinities ($m=2$) as our default choice, which empirically offers the most balanced trade-off between target-domain adaptation and source-structure preservation.

\subsection{Latent Coupling via Generative Priors}
\label{sec:method:generative_prior}

To leverage diverse state-of-the-art pretrained generative priors without resorting to strict architectural modifications, we propose a mechanism called latent coupling. Our core intuition is that if two images share the underlying semantic structure but belong to different visual domains, their generation trajectories can be effectively coupled through a shared latent representation.

To actualize this shared latent space, we rely on the invertibility of generative models~\cite{ddim, edict, ddib}. 
Rather than injecting spatial features directly into the network layers, we incorporate deterministic inversion to map a source image backward to its corresponding latent origin. 
We then initialize the target-conditioned generation process from this latent. 
This mechanism preserves the natural noise-to-image trajectory expected by the pretrained prior, while the domain condition gracefully steers the synthesis toward the target domain.

Formally, let $\mathcal{G}_\theta(\cdot; c)$ denote the conditional generation function of a pretrained generative model, encompassing probability flow ODE and flow-matching formulations
~\cite{scoresde, flowmatching}. Given a source image $x_A$ and its domain condition $c_A$, we deterministically invert $x_A$ through $\mathcal{G}_\theta$ to obtain a source-associated latent state:
\begin{equation}
    x_{A,T} = \mathcal{G}_\theta^{-1}(x_A; c_A).
    \label{eq:source_inversion}
\end{equation}
While applying the deterministic generation to $x_{A,T}$ with the original condition $c_A$ would simply reconstruct the source image $x_A$, we instead substitute $c_A$ with the target condition $c_B$ to drive domain translation.
We apply the generative process to obtain the translated image:
\begin{equation}
    \tilde{x}_{A\rightarrow B} = \mathcal{G}_\theta(x_{A,T}; c_B).
    \label{eq:target_sampling}
\end{equation}
This process couples both the inversion trajectory (conditioned on $c_A$) and the generation trajectory (conditioned on $c_B$) at the identical latent origin $x_{A,T}$.
For inference, the complete translation process is thus naturally expressed as a composite function of the inverse and generation steps: $\tilde{x}_{A\rightarrow B} = \mathcal{T}_\theta(x_A)=\mathcal{G}_\theta(\mathcal{G}_\theta^{-1}(x_A; c_A); c_B)$.
During training, this structurally aligned output $\tilde{x}_{A\rightarrow B}$ is optimized via our $\mathcal{L}_{\mathrm{AFA}}$ and $\mathcal{L}_{\mathrm{SP}}$, with gradients flowing end-to-end through this composite function, seamlessly uniting the generative prior with our unpaired translation constraints.

\subsection{Overall Training Objective}
\label{sec:method:objective}
The full training objective combines our two proposed losses with an auxiliary adversarial regularizer $\mathcal{L}_{\mathrm{ADV}}$:
\begin{equation}
\label{eq:overall_objective}
\mathcal{L}=
\lambda_{\mathrm{AFA}}\mathcal{L}_{\mathrm{AFA}}
+
\lambda_{\mathrm{SP}}\mathcal{L}_{\mathrm{SP}}
+
\lambda_{\mathrm{ADV}}\mathcal{L}_{\mathrm{ADV}},
\end{equation}
where $\lambda_{\mathrm{AFA}}$, $\lambda_{\mathrm{SP}}$, and $\lambda_{\mathrm{ADV}}$ are hyperparameters of each term. 
The inclusion of $\mathcal{L}_{\mathrm{ADV}}$ serves a complementary purpose: while our anchored feature alignment ($\mathcal{L}_{\mathrm{AFA}}$) drives fine-grained, local semantic adaptation, the adversarial regularizer enforces global image realism and macroscopic domain alignment. 
For $\mathcal{L}_{\mathrm{ADV}}$, we adopt the discriminator architectures of CycleGAN-Turbo~\citep{cyclegan-turbo}.

\section{Experiments}
\label{sec:experiments}
\begin{table*}[t]
    \centering
    \small
    \setlength{\tabcolsep}{1.8pt}
    \renewcommand{\arraystretch}{1.12}
    {
    \begin{tabular}{@{}llcccccccc@{}}
        \toprule
        &
        & \multicolumn{2}{c}{Horse $\rightarrow$ Zebra}
        & \multicolumn{2}{c}{Zebra $\rightarrow$ Horse}
        & \multicolumn{2}{c}{Day $\rightarrow$ Night}
        & \multicolumn{2}{c}{Night $\rightarrow$ Day} \\
        \cmidrule(lr){3-4}
        \cmidrule(lr){5-6}
        \cmidrule(lr){7-8}
        \cmidrule(lr){9-10}
        Method
        & Backbone
        & FID $\downarrow$
        & \makecell{DSD $\downarrow$}
        & FID $\downarrow$
        & \makecell{DSD $\downarrow$}
        & FID $\downarrow$
        & \makecell{DSD $\downarrow$}
        & FID $\downarrow$
        & \makecell{DSD $\downarrow$} \\
        \midrule

        SDEdit~\cite{sdedit}
        & \multirow{3}{*}{SD3~\cite{sd3.0}}
        & 52.5 & 6.2
        & 173.6 & 6.7
        & 139.0 & 4.7
        & 150.2 & 6.5 \\
        
        FlowEdit~\cite{flowedit}
        &
        & 66.2 & 3.8
        & 151.3 & 4.0
        & 108.8 & 2.3
        & 130.5 & 3.0 \\
        
        FlowAlign~\cite{flowalign}
        &
        & 44.4 & 6.5
        & 166.5 & 6.2
        & 109.7 & 0.9
        & 123.1 & 1.9 \\
        
        \midrule
        
        CycleGAN-Turbo~\cite{cyclegan-turbo}
        & SD-Turbo~\cite{sd-turbo}
        & 45.7 & 2.4
        & 128.6 & 2.1
        & 41.1 & 3.1
        & 57.9 & 3.3 \\

        CycleVAR~\cite{cyclevar}
        & Infinity~\cite{infinity}
        & 41.1 & 2.1
        & 126.4 & 2.6
        & 38.9 & 3.5
        & 52.8 & 3.4 \\

        \midrule
        
        \multirow{2}{*}{\textbf{Ours}}
        & SD-Turbo~\cite{sd-turbo}
        & 41.5 & 1.5
        & 112.3 & 2.0
        & 37.7 & 2.5
        & 54.9 & 3.1 \\
        
        & PixelGen~\cite{pixelgen}
        & 37.8 & 1.8
        & 109.2 & 1.8
        & 36.2 & 2.7
        & 53.0 & 3.3 \\
        
        \bottomrule
    \end{tabular}
    }
    \caption{Natural-domain unpaired image-to-image translation.
    Quantitative comparison on the Horse$\leftrightarrow$Zebra and Day$\leftrightarrow$Night benchmarks.
    Each translation direction is evaluated using FID and DINO structure distance (DSD).
    Backbone denotes the pretrained generative model used by each method.
    }
    \label{tab:main_comparison_general}
\end{table*}

\subsection{Experimental Setup}
\label{sec:exp_setup}

\noindent \textbf{Datasets.}\ \ 
We evaluate \ours{} on unpaired image-to-image translation benchmarks spanning natural images and medical cross-modality translation.
For natural-image translation, we use Horse$\leftrightarrow$Zebra and Day$\leftrightarrow$Night following the protocols of CycleGAN-Turbo~\cite{cyclegan-turbo} and CycleVAR~\cite{cyclevar}.
For medical translation, we construct an MRI$\leftrightarrow$CT benchmark from SynthRAD2023~\cite{synthrad2023}.
Beyond natural-image translation, MRI$\leftrightarrow$CT provides a more challenging cross-modality setting, as MRI and CT differ in intensity statistics and tissue-contrast patterns.
We create the unpaired training setting by splitting subjects into disjoint MRI-only and CT-only training groups, ensuring that no paired MRI--CT supervision is used during training. Paired MRI--CT test images are used for evaluation.

\noindent \textbf{Baselines.}\ \ 
We compare \ours{} with recent state-of-the-art methods covering two representative settings: training-free editing with pretrained generative models and training-based unpaired image-to-image translation.
For training-free editing, we include SDEdit~\cite{sdedit}, FlowEdit~\cite{flowedit}, and FlowAlign~\cite{flowalign}, which perform translation at inference time without task-specific unpaired training; we evaluate these methods using the official FlowAlign codebase~\cite{flowalign_code}.
For training-based unpaired translation, we include CycleGAN-Turbo~\cite{cyclegan-turbo} and CycleVAR~\cite{cyclevar}, which adapt pretrained diffusion and visual autoregressive backbones, respectively, for unpaired image translation.
We obtain all reported results for CycleGAN-Turbo and CycleVAR under our evaluation protocol. We use the official CycleGAN-Turbo implementation~\cite{img2img_turbo_code} and reimplement CycleVAR based on the original paper, as no official code was available at the time of our experiments.

\noindent \textbf{Evaluation Metrics.}\ \ 
For all translation tasks, we report FID~\cite{fid}, which measures the distributional discrepancy between translated images and real target-domain images.
For natural-image translation, we additionally follow prior works~\cite{cyclegan-turbo, cyclevar} and report DINO structure distance (DSD)~\cite{splice}, which measures the structural consistency between the source and translated images.
For MRI$\leftrightarrow$CT translation, paired target images are available in the test set, so we further report MAE, PSNR, and SSIM~\cite{ssim} against the ground-truth targets to measure pixel-level intensity error, signal fidelity, and structural similarity, respectively.

\noindent \textbf{Implementation Details.}\ \ 
Unless otherwise specified, we use PixelGen~\cite{pixelgen} as the default generative backbone and a frozen DINOv2-B~\cite{dinov2} encoder as the default feature extractor.
We adapt the translator with LoRA~\cite{hu2022lora}.
The adversarial objective follows the discriminator architecture and loss formulation of CycleGAN-Turbo~\cite{cyclegan-turbo}.
We set $\lambda_{\mathrm{AFA}}=5.0$, $\lambda_{\mathrm{SP}}=1.0$, and $\lambda_{\mathrm{ADV}}=0.1$ unless otherwise specified.
We optimize the LoRA parameters with AdamW~\cite{adamw} using a constant learning rate of $1\times10^{-5}$, batch size 8, EMA decay 0.999, and four B200 GPUs.

\subsection{Main Results}
\label{sec:main_results}

\noindent \textbf{Comparisons in the Natural Domain.}\ \
\cref{tab:main_comparison_general} reports quantitative results on natural-domain benchmarks.
Training-free editing baselines generally underperform, either failing to adapt to the target domain or degrading source structure, as indicated by the trade-off between FID and DSD.
This suggests that test-time use of pretrained priors alone is insufficient for domain-specific unpaired translation.
Among training-based methods, \ours{} with SD-Turbo consistently improves over CycleGAN-Turbo~\citep{cyclegan-turbo}, which uses the same backbone.
Notably, the same model also achieves better results than CycleVAR~\citep{cyclevar} on most metrics, successfully overcoming the architectural disadvantage compared to CycleVAR's stronger Infinity~\cite{infinity}.
These results demonstrate the effectiveness of our proposed framework compared with recent state-of-the-art cycle-consistency-based approaches. 
Furthermore, replacing the SD-Turbo backbone with PixelGen~\cite{pixelgen} yields better overall performance.
This seamless integration of fundamentally different architectures—from a one-step U-Net latent diffusion model to a multi-step DiT-based raw pixel flow model—is made possible by our latent coupling mechanism.

\noindent \textbf{Comparisons in the Medical Domain.}\ \ 
\begin{table*}[t]
    \centering
    \small
    \setlength{\tabcolsep}{3.0pt}
    \renewcommand{\arraystretch}{1.12}
    \begin{tabular}{@{}lcccccccc@{}}
        \toprule
        &
        \multicolumn{4}{c}{MRI $\rightarrow$ CT}
        & \multicolumn{4}{c}{CT $\rightarrow$ MRI} \\
        \cmidrule(lr){2-5}
        \cmidrule(lr){6-9}
        Method
        & FID $\downarrow$
        & MAE $\downarrow$
        & PSNR $\uparrow$
        & SSIM $\uparrow$
        & FID $\downarrow$
        & MAE $\downarrow$
        & PSNR $\uparrow$
        & SSIM $\uparrow$ \\
        \midrule
        
        SDEdit~\cite{sdedit}
        & 213.2 & 0.0979 & 14.6 & 0.5064
        & 169.0 & 0.0965 & 14.3 & 0.5295 \\
        
        FlowEdit~\cite{flowedit}
        & 190.5 & 0.0893 & 15.3 & 0.4648
        & 156.5 & 0.0889 & 15.1 & 0.5449 \\
        
        FlowAlign~\cite{flowalign}
        & 170.4 & 0.0834 & 15.9 & 0.4422
        & 180.5 & 0.0839 & 15.8 & 0.4739 \\
        
        \midrule
        
        CycleGAN-Turbo~\cite{cyclegan-turbo}
        & 92.2 & 0.0564 & 18.5 & 0.7500
        & 138.0 & 0.0819 & 15.5 & 0.6519 \\

        CycleVAR~\cite{cyclevar}
        & 81.3 & 0.0674 & 17.6 & 0.6535
        & 79.5 & 0.0866 & 15.1 & 0.6133 \\
        
        \midrule
        
        \textbf{Ours}
        & 71.2 & 0.0383 & 20.7 & 0.7896
        & 67.3 & 0.0793 & 15.6 & 0.6616 \\

        \bottomrule
    \end{tabular}
    \caption{Medical-domain unpaired image-to-image translation. Quantitative comparison on the MRI$\leftrightarrow$CT benchmark constructed from SynthRAD2023. Models are trained with unpaired MRI and CT images, while evaluation uses paired MRI--CT test images with FID, MAE, PSNR, and SSIM.}
    \label{tab:main_comparison_medical}
\end{table*}
\begin{figure*}[t]
    \centering
    \includegraphics[width=0.95\linewidth]{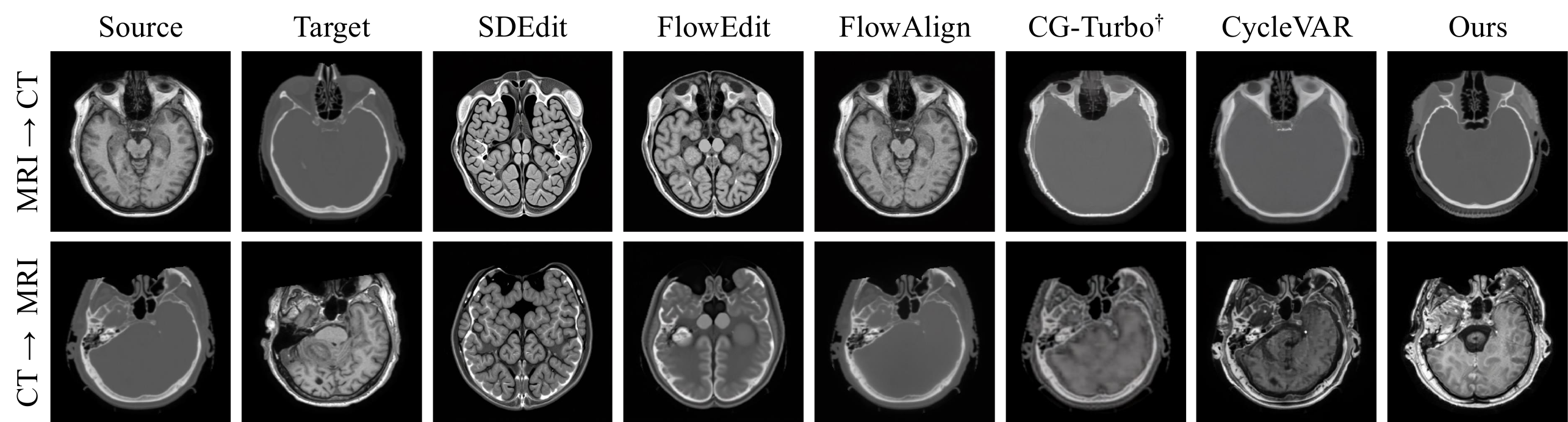}
    \caption{Qualitative results on MRI$\leftrightarrow$CT translation. $\dagger$ denotes CycleGAN-Turbo.}
    \label{fig:qual_medical}
\end{figure*}
\cref{tab:main_comparison_medical} reports quantitative results on medical cross-modality translation.
Compared with natural-image translation, MRI$\leftrightarrow$CT involves a stronger domain shift because the same anatomical structure appears with substantially different contrast and visual patterns across the two modalities.
Therefore, successful translation requires adapting the image to the target modality while preserving the underlying anatomy.
Training-free editing baselines significantly struggle under this strong modality shift, suggesting that pretrained priors alone do not capture the modality-specific anatomical correspondence required for MRI$\leftrightarrow$CT translation.
Compared with training-based baselines, \ours{} achieves strong performance on most of the evaluated metrics in both directions.
Importantly, the evaluation metrics used in this task rely on GT translation and are therefore not directly optimized by our structure preservation loss.
The favorable results obtained by \ours{} despite this decoupling suggest that our affinity-based loss is not merely a metric-optimizing heuristic.
Furthermore, the lower FID suggests that our explicit feature-space matching effectively promotes target-modality realism.
By establishing semantic correspondences through target-domain anchors and preserving source-side affinity structure, \ours{} produces high-fidelity target-modality appearances, as illustrated in \cref{fig:qual_medical}.
In contrast, under severe information asymmetry, cycle-consistency-based methods struggle to achieve faithful cross-modality translation, as strict reconstruction constraints can limit adaptation to the target domain~\cite{chu2017cyclegan_steganography}.

\subsection{Ablation Studies}
\label{sec:ablations}

\begin{table}[t]
    \centering
    \small
    \setlength{\tabcolsep}{3.0pt}
    \renewcommand{\arraystretch}{1.12}
    {
        \begin{tabular}{@{}cccc cc cc@{}}
            \toprule
            &
            \multicolumn{3}{c}{Loss terms}
            & \multicolumn{2}{c}{Horse $\rightarrow$ Zebra}
            & \multicolumn{2}{c}{Zebra $\rightarrow$ Horse} \\
            \cmidrule(lr){2-4}
            \cmidrule(lr){5-6}
            \cmidrule(lr){7-8}

            & $\mathcal{L}_{\mathrm{AFA}}$
            & $\mathcal{L}_{\mathrm{SP}}$
            & $\mathcal{L}_{\mathrm{ADV}}$
            & FID $\downarrow$
            & DSD $\downarrow$
            & FID $\downarrow$
            & DSD $\downarrow$ \\
            \midrule

            (1) & \cmark & \xmark & \xmark
            & 32.9 & 6.7
            & 123.6 & 5.6 \\

            (2) & \xmark & \cmark & \xmark
            & 236.0 & 0.1
            & 234.5 & 0.1 \\

            (3) & \cmark & \cmark & \xmark
            & 38.3 & 1.8
            & 110.9 & 1.8 \\

            (4) & \cmark & \cmark & \cmark
            & 37.8 & 1.8
            & 109.2 & 1.8 \\

            \bottomrule
        \end{tabular}
    }
    \caption{
        Ablation of training objectives on Horse$\leftrightarrow$Zebra translation.
        Contribution of each objective term, evaluated using FID and
        DINO structure distance (DSD).
    }
    \label{tab:loss_ablation_horse_zebra}
\end{table}

\begin{figure}[!ht]
    \centering
    \includegraphics[width=\linewidth]{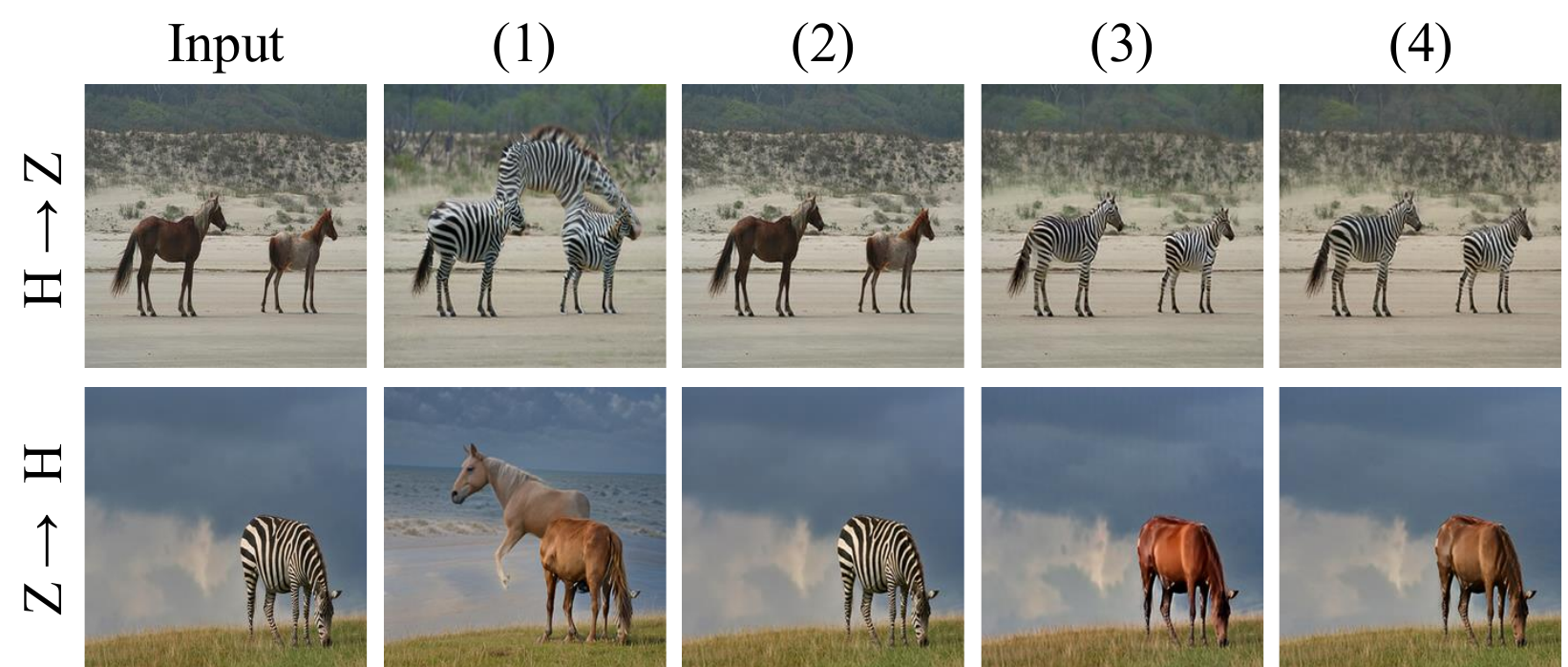}
    \caption{Qualitative results of the training objective ablation in \cref{tab:loss_ablation_horse_zebra}.
    H$\rightarrow$Z and Z$\rightarrow$H denote Horse$\rightarrow$Zebra and Zebra$\rightarrow$Horse, respectively.}
    \label{fig:qual_loss_able}
\end{figure}

\noindent \textbf{Training Objectives.}\ \ 
\cref{tab:loss_ablation_horse_zebra} and \cref{fig:qual_loss_able} ablate the objective terms in
\cref{eq:overall_objective} on Horse$\leftrightarrow$Zebra translation quantitatively and qualitatively.
Rows (1) and (2) show that each explicit matching objective alone is insufficient.
With only $\mathcal{L}_{\mathrm{AFA}}$ in row (1), anchored feature alignment provides target-domain appearance guidance only, without enforcing source-structure consistency, leading to degraded DSD.
With only $\mathcal{L}_{\mathrm{SP}}$ in row (2), the model strongly preserves the source structure, yielding low DSD, but receives no direct target-domain appearance guidance and therefore produces poor FID.
By contrast, jointly optimizing $\mathcal{L}_{\mathrm{AFA}}$ and $\mathcal{L}_{\mathrm{SP}}$ in row (3) yields effective unpaired translation, with FID and DSD approaching those of the full model in row (4).
Adding the auxiliary adversarial regularizer $\mathcal{L}_{\mathrm{ADV}}$ in row (4) provides only a small gain, suggesting that the main effect comes from the explicit matching objectives.

\begin{table}[t]
    \centering
    \small
    \setlength{\tabcolsep}{3.0pt}
    \renewcommand{\arraystretch}{1.12}
    {
        \begin{tabular}{@{}lcccc@{}}
            \toprule
            &
            \multicolumn{2}{c}{Horse $\rightarrow$ Zebra}
            & \multicolumn{2}{c}{Zebra $\rightarrow$ Horse} \\
            \cmidrule(lr){2-3}
            \cmidrule(lr){4-5}

            Feature pool
            & FID $\downarrow$
            & DSD $\downarrow$
            & FID $\downarrow$
            & DSD $\downarrow$ \\
            \midrule

            Single image
            & 38.6 & 2.0
            & 126.5 & 2.0 \\

            Full batch
            & 37.8 & 1.8
            & 109.2 & 1.8 \\

            \bottomrule
        \end{tabular}
    }
    \caption{
        Effect of feature-pool configuration on Horse$\leftrightarrow$Zebra translation.
        We compare different feature pools for target-anchored feature aggregation
        using FID and DINO structure distance (DSD).
    }
    \label{tab:pool_size_ablation_horse_zebra}
\end{table}
\begin{table}[t]
    \centering
    \small
    \setlength{\tabcolsep}{3.5pt}
    \renewcommand{\arraystretch}{1.12}
    {
        \begin{tabular}{@{}lcccc@{}}
            \toprule
            &
            \multicolumn{2}{c}{Horse $\rightarrow$ Zebra}
            & \multicolumn{2}{c}{Zebra $\rightarrow$ Horse} \\
            \cmidrule(lr){2-3}
            \cmidrule(lr){4-5}

            Matching strategy
            & FID $\downarrow$
            & DSD $\downarrow$
            & FID $\downarrow$
            & DSD $\downarrow$ \\
            \midrule

            Raw feature
            & 48.2 & 0.6
            & 126.8 & 0.9 \\

            1st-order affinity
            & 40.7 & 1.2
            & 112.3 & 1.5 \\

            2nd-order affinity
            & 37.8 & 1.8
            & 109.2 & 1.8 \\

            3rd-order affinity
            & 35.6 & 4.1
            & 97.6 & 4.2 \\

            \bottomrule
        \end{tabular}
    }
    \caption{
        Effect of relation order on Horse$\leftrightarrow$Zebra translation.
        We evaluate the relation order used in $\mathcal{L}_{\mathrm{SP}}$
        in terms of FID and DINO structure distance (DSD).
    }
    \label{tab:relation_order_ablation_horse_zebra}
\end{table}

\noindent \textbf{Feature-pool Size.}\ \ 
\cref{tab:pool_size_ablation_horse_zebra} ablates the feature pool $\mathcal{K}$ over which each target anchor $q$ computes the affinity weights $w(q,k)$ in \cref{eq:anchor_conditioned_representation}.
We compare a single-image pool, where each anchor attends only to patch features from one real-target image and one translated image, with our default full-batch pool, where the real-target pool $\mathcal{F}_B$ and the translated pool $\tilde{\mathcal{F}}_{A\rightarrow B}$ are constructed by concatenating patch features from all real target images and all translated $A\rightarrow B$ images in the mini-batch, respectively.
Using the full-batch pool consistently improves both FID and DSD in both directions.
A larger pool provides broader coverage of target-domain local patterns, making it more likely that each anchor can aggregate patches with compatible semantics.
In contrast, a single-image pool can be biased by the accidental content of one image or may lack a suitable matching region for a given anchor, resulting in noisier target--translation alignment.
These results support batch-level aggregation as a more stable design for anchored feature alignment.

\begin{table}[t]
    \centering
    \small
    \setlength{\tabcolsep}{3.0pt}
    \renewcommand{\arraystretch}{1.12}

    {
        \begin{tabular}{@{}ccccccc@{}}
            \toprule
            \multirow{2}{*}{} &
            \multirow{2}{*}{Prior} &
            \multirow{2}{*}{\begin{tabular}[c]{@{}c@{}}Latent\\Coupling\end{tabular}} &
            \multicolumn{2}{c}{Horse $\rightarrow$ Zebra}
            & \multicolumn{2}{c}{Zebra $\rightarrow$ Horse} \\
            \cmidrule(lr){4-5}
            \cmidrule(lr){6-7}

            & 
            & 
            & FID $\downarrow$
            & DSD $\downarrow$
            & FID $\downarrow$
            & DSD $\downarrow$ \\
            \midrule

            (1) & \xmark & \xmark
            & 116.2 & 3.4
            & 144.0 & 4.2 \\

            (2) & \cmark & \xmark
            & 32.5 & 3.6
            & 97.4 & 2.9 \\

            (3) & \cmark & \cmark
            & 37.8 & 1.8
            & 109.2 & 1.8 \\

            \bottomrule
        \end{tabular}
    }
    \caption{
        Ablation of the generative prior and latent coupling on Horse$\leftrightarrow$Zebra translation.
        Prior denotes the use of the pretrained generative prior.
        Performance is evaluated using FID and DINO structure distance (DSD).
    }
    \label{tab:ablation_prior_translation}
\end{table}

\begin{figure}[t]
    \centering  
    \includegraphics[width=\linewidth]{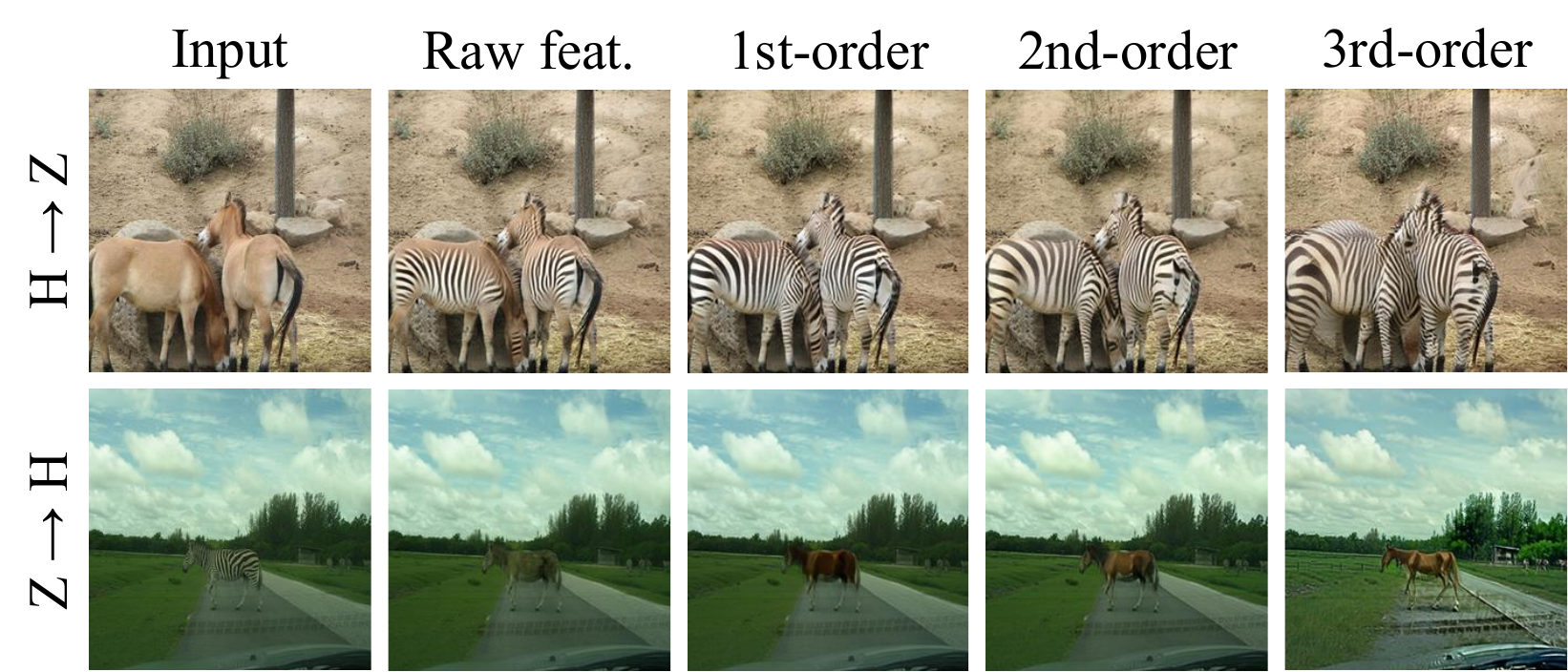}
    \caption{Qualitative results of the higher-order affinity ablation in \cref{tab:relation_order_ablation_horse_zebra}.
    H$\rightarrow$Z and Z$\rightarrow$H denote Horse$\rightarrow$Zebra and Zebra$\rightarrow$Horse, respectively.}
    \label{fig:qual_order_abl}    
\end{figure}

\noindent \textbf{Higher-order Affinity.}\ \
\cref{tab:relation_order_ablation_horse_zebra} analyzes how the order of the affinity map used in $\mathcal{L}_{\mathrm{SP}}$ in \cref{eq:sp_loss_ab} affects the structure--appearance trade-off.
Raw patch matching achieves the lowest DSD by tightly constraining translated patches to their source counterparts, but this also preserves source-domain appearance and limits target adaptation, resulting in worse FID.
Considering both qualitative and quantitative aspects, second-order affinity demonstrates a balanced trade-off; it qualitatively preserves strong structural consistency, as shown in \cref{fig:qual_order_abl}.
In contrast, extending to third-order relations pushes the target adaptation too far, leading to a severe degradation in spatial organization.

\noindent \textbf{Generative Prior and Latent Coupling.}\ \ 
\cref{tab:ablation_prior_translation} evaluates the role of the pretrained generative prior and the effectiveness of our latent coupling mechanism.
As shown in rows (1) and (2), removing the generative prior substantially degrades FID in both directions, indicating that our alignment objectives alone are insufficient to ensure effective target-domain adaptation.
This supports our design choice of imposing structural constraints directly upon a pretrained generative prior rather than learning the translation solely from scratch.
Building upon this prior, rows (2) and (3) demonstrate the crucial role of latent coupling. 
Compared to direct translation in row (2)—which naively shifts the source input distribution toward the generation process—latent coupling in row (3) maps the source image back to a shared state on the pretrained generative trajectory before performing target-conditioned sampling. 
This mechanism allows \ours{} to fully exploit the generative prior while rigorously preserving the structural integrity of the source, leading to a significant improvement in DSD.

\section{Conclusion}
\label{sec:conclusion}
In this work, we present \ours{}, a framework that reintroduces explicit matching supervision into unpaired image-to-image translation.
Our framework combines anchored feature alignment for target-domain adaptation with higher-order affinity matching for source-structure preservation.
Through latent coupling, \ours{} integrates these explicit matching objectives with the generative trajectories of diverse pretrained models without architectural modifications.
Extensive experiments show that \ours{} achieves state-of-the-art performance on translation benchmarks.

\section*{Acknowledgments}
This research was supported by MSIT (IITP: IITP-2026-RS-2024-00436857, IITP-2026-RS-2020-II201819, IITP-2026-RS-2025-02304828, RS-2026-25507282, RS-2026-25585074; NRF: RS-2025-23523979), MCST (KOCCA: RS-2026-25506607, RS-2024-00345025), MND (RS-2026-25551943) and MSS (RS-2026-25630091). This research was also supported by the ``Advanced GPU Utilization Support Program'' funded by the Government of the Republic of Korea (MSIT).

\bibliography{aaai2027}

\clearpage
\appendix
\setcounter{figure}{0}
\setcounter{table}{0}
\setcounter{equation}{0}
\renewcommand{\thefigure}{S\arabic{figure}}
\renewcommand{\thetable}{S\arabic{table}}
\renewcommand{\theequation}{S\arabic{equation}}

\twocolumn[%
  \centering
  {\LARGE\bfseries Supplementary Material\par}
  \bigskip
]

\section{Implementation Details}
\label{sec:supp_implementation}

\noindent\textbf{Model adaptation.}\quad
We keep the pretrained generator weights fixed.
We train the adversarial discriminators jointly with LoRA adapters in the attention layers of the denoiser.
For PixelGen, we apply LoRA to the \texttt{qkv}, \texttt{qkv\_x}, \texttt{kv\_y}, and output projections with rank $r=256$ and scaling factor $\alpha=256$.
For SD-Turbo and SD2.1, we apply LoRA to the query, key, value, and output projections of the U-Net with $r=\alpha=512$.
We disable LoRA dropout for all three backbones.

\noindent\textbf{Inversion and generation.}\quad
For both inversion and generation, we use DDIM with SD-Turbo and SD2.1 and Euler integration with PixelGen.
SD-Turbo uses one inversion step and one generation step during both training and inference.
For SD2.1 and PixelGen, we sample $n$ uniformly from $\{1,\ldots,18\}$ at each training iteration and use $n$ steps for inversion and $n$ steps for generation.
At inference, we set $n=18$ for both models.

\noindent\textbf{Optimization.}\quad
For all methods that require training, we run 20,000 iterations and select checkpoints based on test-set performance.
For \ours{}, we use the learning rate, batch size, and loss weights specified in \cref{sec:exp_setup}.
We use AdamW with $\beta_1=0.9$, $\beta_2=0.999$, $\epsilon=10^{-8}$, and zero weight decay.
We train with BF16 mixed precision and clip gradients at $1.0$.

\noindent\textbf{Feature matching.}\quad
We compute anchored feature alignment (AFA) and structural preservation (SP) at three scales: full, half, and quarter resolution relative to the native feature maps.
We average each loss across the three scales.
We set the softmax temperatures to $0.3$ for AFA and $0.1$ for SP.
For SP, we apply softmax to each row of the affinity maps computed from the source and translated images.
At each patch location, we denote the two resulting distributions by $P_{\mathrm{src}}$ and $P_{\mathrm{trans}}$, respectively, and compute $D_{\mathrm{KL}}(P_{\mathrm{src}}\|P_{\mathrm{trans}})$.

\section{Datasets and Evaluation Protocols}
\label{sec:supp_dataset_evaluation}

\noindent\textbf{Horse$\leftrightarrow$Zebra.}\quad
We follow the protocol of CycleGAN-Turbo and CycleVAR~\cite{cyclegan-turbo,cyclevar}.
The training set contains 1,067 horse images and 1,334 zebra images, and the test set contains 120 horse images and 140 zebra images.
During training, we resize each image to $286\times286$, randomly crop it to $256\times256$, and apply random horizontal flips.
At test time, we resize each image directly to $256\times256$ without augmentation.
We use the prompts ``picture of a horse'' and ``picture of a zebra'' for the horse and zebra domains, respectively.

\noindent\textbf{Day$\leftrightarrow$Night.}\quad
Following CycleGAN-Turbo and CycleVAR~\cite{cyclegan-turbo,cyclevar}, we train on 36,728 daytime images and 27,971 nighttime images from BDD100K~\cite{bdd100k}.
We evaluate on 500 daytime images and 500 nighttime images from the BDD100K validation split.
We resize all images to $512\times512$ for both training and evaluation.
We use ``driving in the day'' for daytime scenes and ``driving in the night'' for nighttime scenes.

\noindent\textbf{MRI$\leftrightarrow$CT.}\quad
We split the brain subset of SynthRAD2023 Task~1~\cite{synthrad2023} into three disjoint groups of subjects.
We train on 13,493 MRI slices from 81 subjects and 13,644 CT slices from a separate group of 81 subjects.
The training data therefore contain no paired MRI and CT scans.
The test set contains 500 paired MRI--CT slices from the remaining 18 subjects.

We extract axial slices from each volume and discard slices in which the body mask covers less than $5\%$ of the image.
For each remaining slice, we expand the bounding box of the body mask by a margin ratio of $0.08$ and resize the resulting crop to $512\times512$.
At test time, we apply the same crop to both modalities in each pair.
We clip CT intensities to $[-1000,2000]$.
After normalization, we convert each grayscale slice to an 8-bit RGB image by replicating the intensity values across all three channels.
We use ``axial brain MRI slice, grayscale medical image'' as the MRI prompt and ``axial brain CT slice, grayscale medical image'' as the CT prompt.

\section{Additional Experimental Results}
\label{sec:supp_additional_results}

\subsection{Effect of the Generative Backbone}
\label{sec:supp_model_ablations}

\Cref{tab:supp_backbone_ablation} compares three generative backbones for Horse$\leftrightarrow$Zebra translation using the same AFA and SP objectives.
SD2.1~\cite{SD2.1} and SD-Turbo~\cite{sd-turbo} operate in latent space, whereas PixelGen~\cite{pixelgen} uses a diffusion transformer to predict $x_0$ in pixel space.
For each backbone, latent coupling uses the final state of inversion to initialize generation in the target domain.

\ours{} achieves competitive performance across all three backbones, with PixelGen yielding the lowest FID in both directions and SD-Turbo achieving the lowest DSD for Horse$\rightarrow$Zebra.
These results support the backbone-agnostic nature of \ours{}, demonstrating its applicability across diverse generative architectures, representation spaces, and sampling configurations without architectural modifications.

\begin{table}[htbp]
    \centering
    \small
    \setlength{\tabcolsep}{3.5pt}
    \renewcommand{\arraystretch}{1.12}
    \begin{tabular}{@{}lcccc@{}}
        \toprule
        \multirow[b]{2}{*}{Backbone}
        & \multicolumn{2}{c}{Horse $\rightarrow$ Zebra}
        & \multicolumn{2}{c}{Zebra $\rightarrow$ Horse} \\
        \cmidrule(lr){2-3}
        \cmidrule(lr){4-5}
        & FID $\downarrow$ & DSD $\downarrow$
        & FID $\downarrow$ & DSD $\downarrow$ \\
        \midrule
        SD2.1 & 40.2 & 1.9 & 111.1 & 1.9 \\
        SD-Turbo & 41.5 & 1.5 & 112.3 & 2.0 \\
        PixelGen & 37.8 & 1.8 & 109.2 & 1.8 \\
        \bottomrule
    \end{tabular}
    \caption{Generative backbones for Horse$\leftrightarrow$Zebra translation with \ours{}.
    At inference, SD-Turbo uses one step for inversion and one for generation.
    SD2.1 and PixelGen each use 18 steps for inversion and 18 for generation.}
    \label{tab:supp_backbone_ablation}
\end{table}

\subsection{Effect of the Feature Encoder}
\label{sec:supp_encoder_ablations}

\begin{table}[htbp]
    \centering
    \small
    \setlength{\tabcolsep}{3.5pt}
    \renewcommand{\arraystretch}{1.12}
    \begin{tabular}{@{}lcccc@{}}
        \toprule
        \multirow[b]{2}{*}{Feature encoder}
        & \multicolumn{2}{c}{Horse $\rightarrow$ Zebra}
        & \multicolumn{2}{c}{Zebra $\rightarrow$ Horse} \\
        \cmidrule(lr){2-3}
        \cmidrule(lr){4-5}
        & FID $\downarrow$ & DSD $\downarrow$
        & FID $\downarrow$ & DSD $\downarrow$ \\
        \midrule
        DINOv1 & 42.5 & 2.0 & 114.1 & 1.8 \\
        DINOv2 & 37.8 & 1.8 & 109.2 & 1.8 \\
        DINOv3 & 43.5 & 1.8 & 116.5 & 1.9 \\
        CLIP & 38.6 & 2.1 & 124.6 & 2.0 \\
        V-JEPA 2.1 & 40.7 & 1.8 & 110.0 & 1.9 \\
        \bottomrule
    \end{tabular}
    \caption{Feature encoders for Horse$\leftrightarrow$Zebra translation with PixelGen.
    We vary the frozen encoder used to compute AFA and SP during training.
    The encoder used to evaluate DSD is the same for all rows.}
    \label{tab:supp_feature_encoder_ablation}
\end{table}

To test whether low DSD scores depend on using DINO features during training, we vary only the encoder used for AFA and SP.
We compare three versions of DINO~\cite{dinov1,dinov2,dinov3} with CLIP~\cite{clip}, trained on image--text pairs, and V-JEPA~2.1~\cite{vjepa21}, trained through masked prediction on images and videos.
We use PixelGen throughout and evaluate DSD in the same DINO feature space for all five encoders.

As shown in \cref{tab:supp_feature_encoder_ablation}, \ours{} achieves competitive performance across different feature encoders, with DINOv2 achieving the lowest FID and tying for the lowest DSD in both directions.
With V-JEPA~2.1, DSD matches that of DINOv2 for Horse$\rightarrow$Zebra (1.8) and differs by only 0.1 for Zebra$\rightarrow$Horse (1.9 vs.\ 1.8).
These results suggest that our matching objectives can preserve source structure without relying exclusively on DINO features.

\subsection{Effect of the Preservation Objective}
\label{sec:supp_sp_cycle}

To isolate the effect of SP, we replace $\mathcal{L}_{\mathrm{SP}}$ in \ours{} with a cycle-consistency loss while keeping the SD-Turbo backbone and all other training settings fixed.
The cycle-consistency variant translates each input to the other domain and back ($A\rightarrow B\rightarrow A$ or $B\rightarrow A\rightarrow B$).
We compare each reconstruction with its input using a combination of $\ell_1$ and LPIPS~\cite{zhang2018lpips} losses.

As shown in \cref{tab:supp_sp_cycle}, SP substantially improves structural preservation at the cost of only modest increases in FID.
Compared with cycle consistency, SP reduces DSD from 3.0 to 1.5 for Horse$\rightarrow$Zebra and from 2.8 to 2.0 for Zebra$\rightarrow$Horse, while FID increases only slightly from 39.2 to 41.5 and from 110.5 to 112.3, respectively.
These results suggest that higher-order affinity matching offers a more favorable trade-off between target-domain adaptation and source-structure preservation.

\begin{table}[htbp]
    \centering
    \small
    \setlength{\tabcolsep}{3.5pt}
    \renewcommand{\arraystretch}{1.12}
    \begin{tabular}{@{}lcccc@{}}
        \toprule
        \multirow[b]{2}{*}{\shortstack{Preservation\\objective}}
        & \multicolumn{2}{c}{Horse $\rightarrow$ Zebra}
        & \multicolumn{2}{c}{Zebra $\rightarrow$ Horse} \\
        \cmidrule(lr){2-3}
        \cmidrule(lr){4-5}
        & FID $\downarrow$ & DSD $\downarrow$ & FID $\downarrow$ & DSD $\downarrow$ \\
        \midrule
        SP    & 41.5 & 1.5 & 112.3 & 2.0 \\
        Cycle & 39.2 & 3.0 & 110.5 & 2.8 \\
        \bottomrule
    \end{tabular}
    \caption{Structural preservation (SP) and cycle consistency (Cycle) on Horse$\leftrightarrow$Zebra.
    Both variants use SD-Turbo and share the same AFA and adversarial objectives.}
    \label{tab:supp_sp_cycle}
\end{table}

\section{Limitations and Future Work}
\label{sec:supp_limitations}

\ours{} assumes that the translated image should retain the spatial layout of the source.
This assumption limits its applicability to tasks that require substantial changes in pose or topology.
In particular, SP compares the relational profiles of patches at the same spatial locations in the source and translated images.
If a limb moves, the patch at its original location may contain background in the translated image.
The two patches can then have very different relational profiles, so SP may penalize a change that the task requires.

A region-adaptive version of SP could relax this constraint where the geometry needs to change while preserving the layout elsewhere.
Another direction is to evaluate whether translated observations improve downstream performance in sim-to-real transfer and other physical AI applications.

\clearpage
\onecolumn
\section{Additional Qualitative Comparisons}
\label{sec:supp_qualitative}

\begin{figure}[!htbp]
    \centering
    \includegraphics[width=0.9\textwidth]{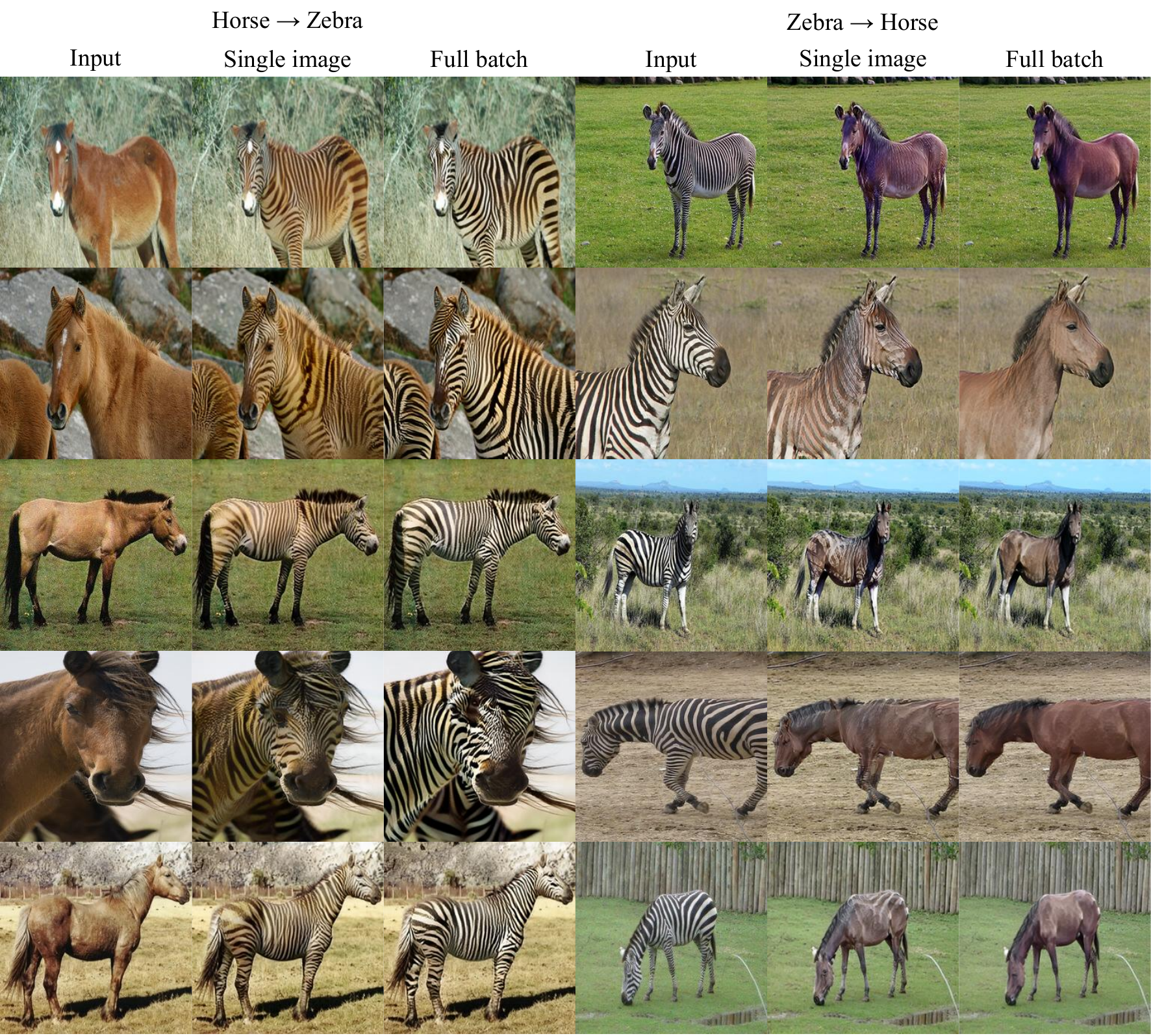}
    \caption{Qualitative comparison of the feature-pool configurations evaluated in \cref{tab:pool_size_ablation_horse_zebra} of the main paper. 
    Compared with a single-image pool, the full-batch pool provides broader target-domain coverage, enabling the translated images to better capture target-domain characteristics.}
    \label{fig:supp_qual_pool}
\end{figure}

\begin{figure}[p]
    \centering
    \includegraphics[width=0.95\textwidth]{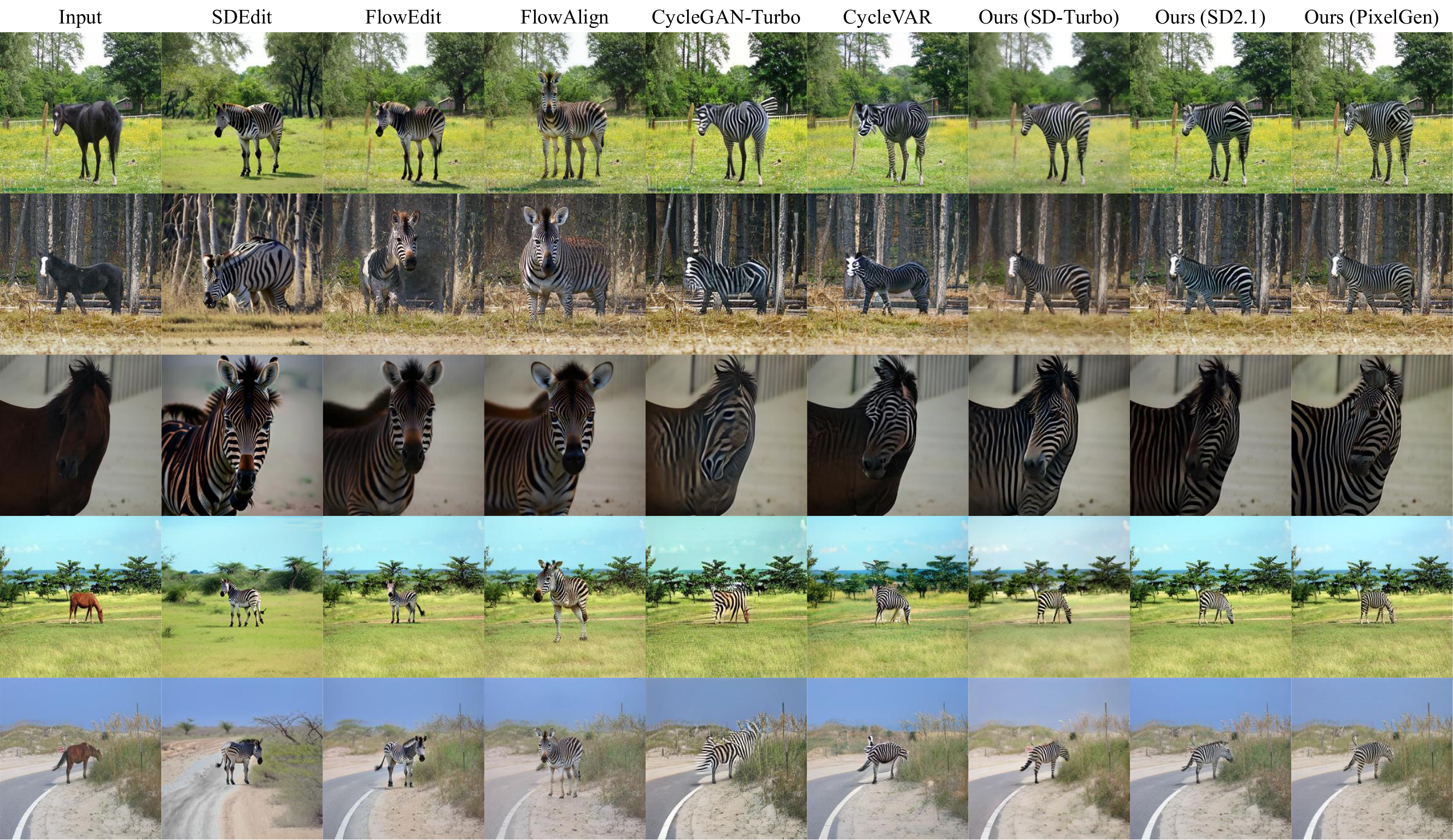}
    \caption{Qualitative comparison on Horse$\rightarrow$Zebra translation.
    \ours{} translates horses into zebras while preserving the original pose, spatial layout, and background structure.}
    \label{fig:supp_qual_h2z}
\end{figure}

\begin{figure}[p]
    \centering
    \includegraphics[width=0.95\textwidth]{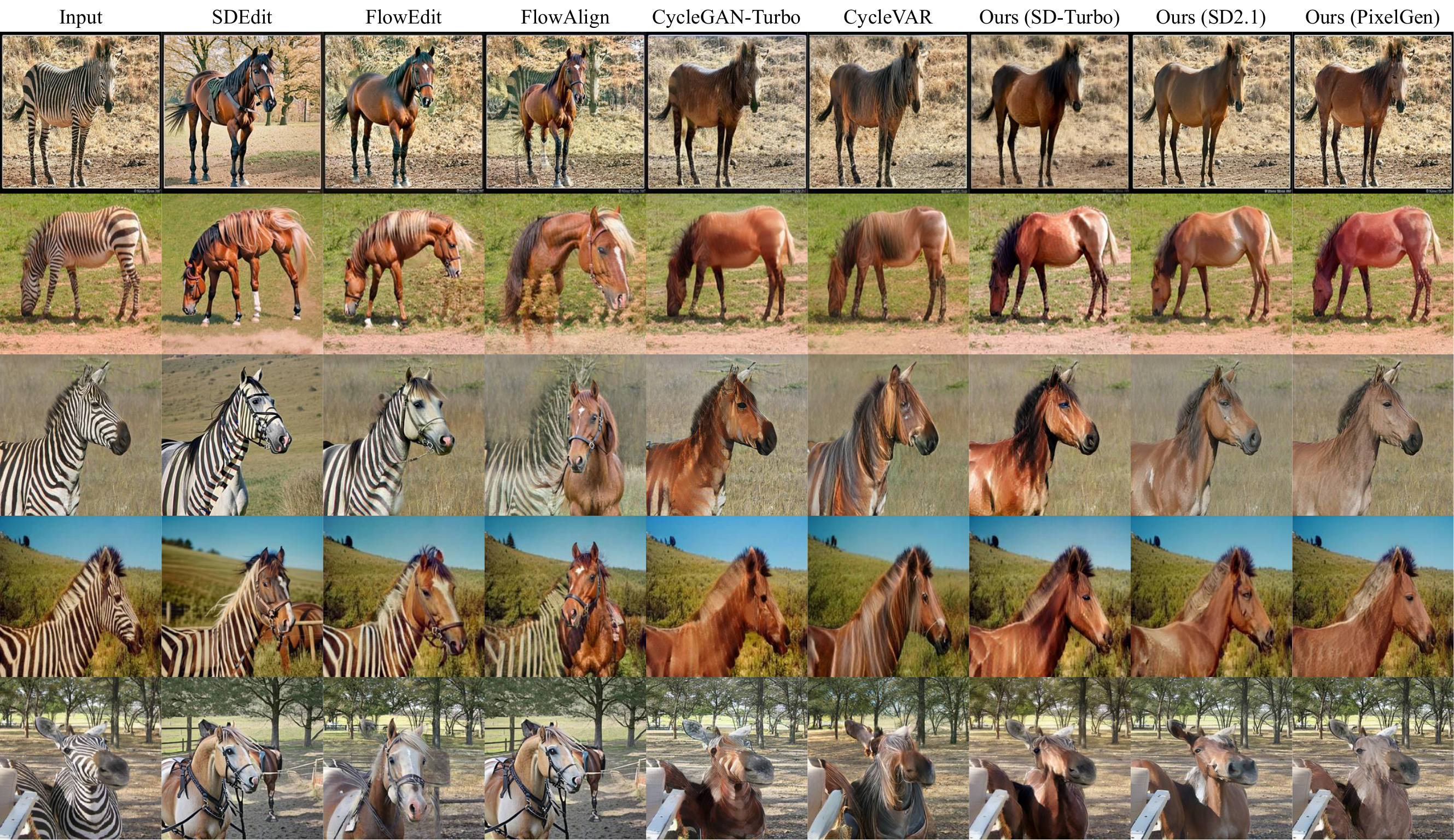}
    \caption{Qualitative comparison on Zebra$\rightarrow$Horse translation.
    \ours{} translates zebras into horses while preserving the original pose, spatial layout, and background structure.}
    \label{fig:supp_qual_z2h}
\end{figure}

\begin{figure}[p]
    \centering
    \includegraphics[width=0.95\textwidth]{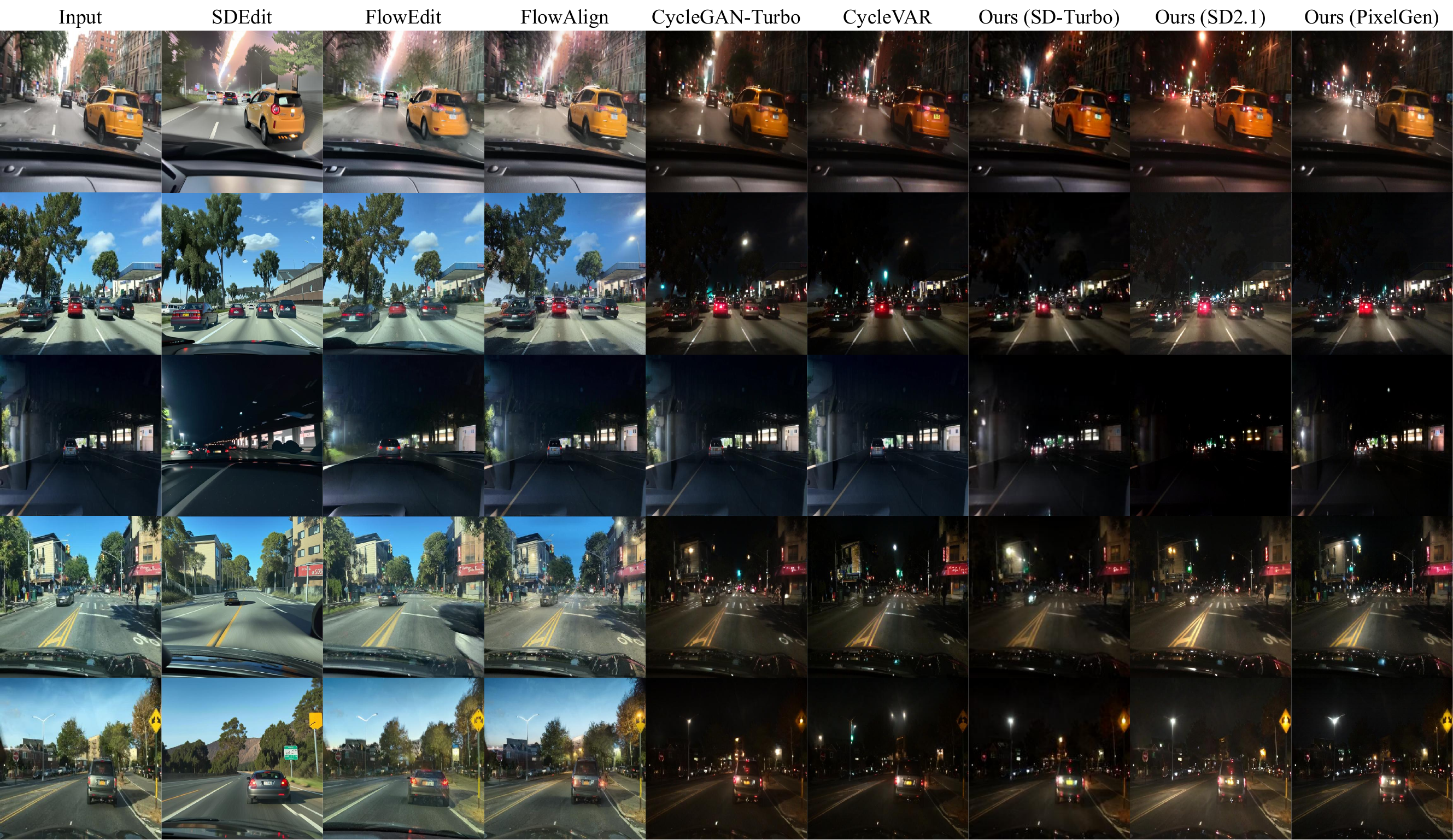}
    \caption{Qualitative comparison on Day$\rightarrow$Night translation.
    \ours{} translates daytime scenes into nighttime scenes while preserving road geometry, scene layout, and source content.}
    \label{fig:supp_qual_d2n}
\end{figure}

\begin{figure}[p]
    \centering
    \includegraphics[width=0.95\textwidth]{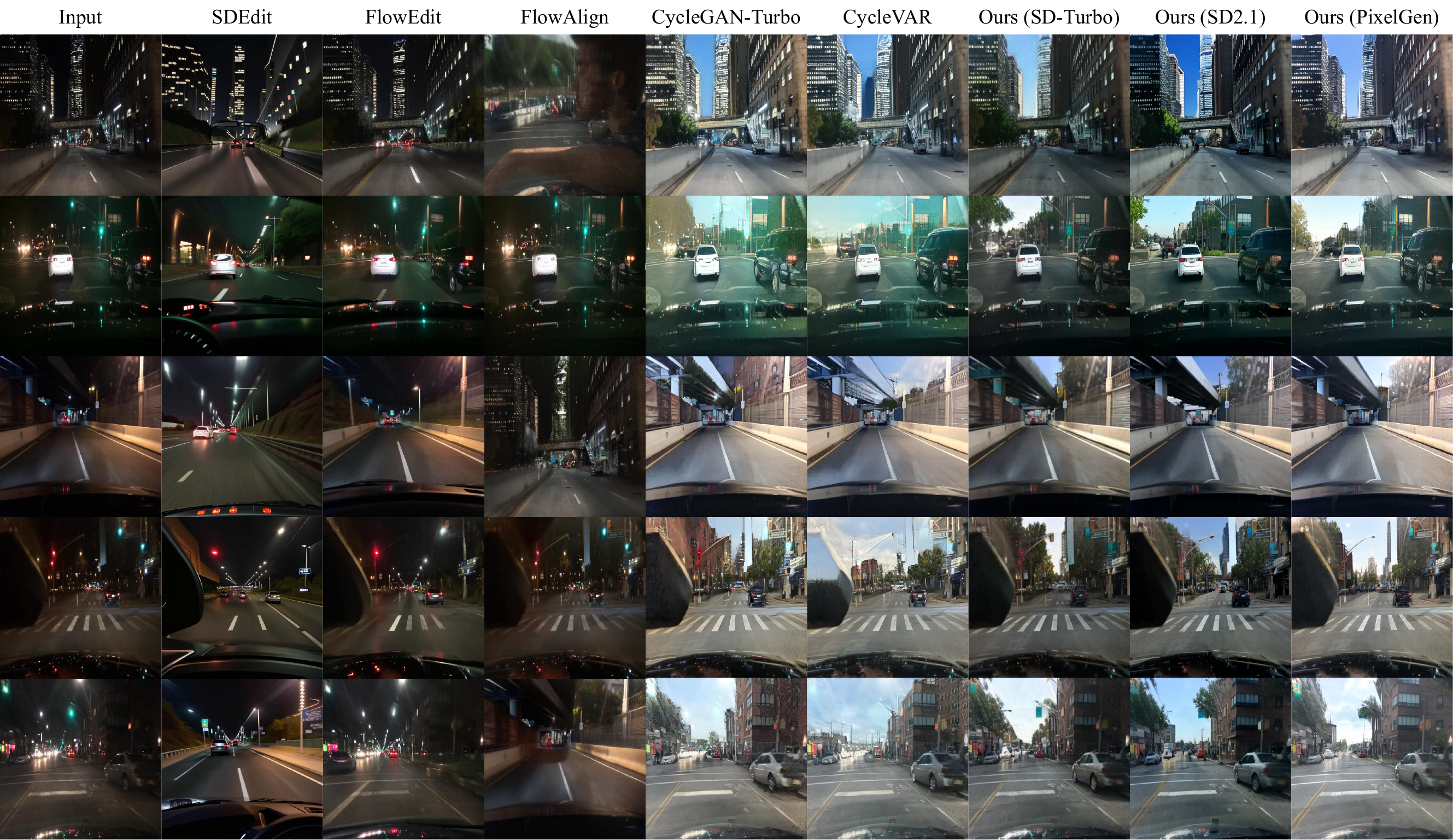}
    \caption{Qualitative comparison on Night$\rightarrow$Day translation.
    \ours{} translates nighttime scenes into daytime scenes while preserving road geometry, scene layout, and source content.}
    \label{fig:supp_qual_n2d}
\end{figure}

\Cref{fig:supp_qual_pool} compares single-image and full-batch feature pools for AFA, complementing the results in \cref{tab:pool_size_ablation_horse_zebra}.
\Cref{fig:supp_qual_h2z,fig:supp_qual_z2h} compare methods on Horse$\leftrightarrow$Zebra, and \cref{fig:supp_qual_d2n,fig:supp_qual_n2d} compare them on Day$\leftrightarrow$Night.
In these four comparisons, the three rightmost columns show \ours{} with SD-Turbo, SD2.1, and PixelGen, from left to right.
\Cref{tab:main_comparison_general} reports quantitative results for the SD-Turbo and PixelGen variants.

\clearpage

\clearpage

\end{document}